\documentclass[10pt]{article}

\usepackage{basecompute}

\basetitle{BaseQuant: High-Fidelity Quantisation\\ for Local LLM Inference}

\author{
  Fabian Waschkowski\thanks{Correspondence: \href{mailto:fabian@basecompute.co}{fabian@basecompute.co}} \quad Prabod Rathnayaka \quad Steve Siu \\
  Kogul Srikandabala \quad Isura Manchanayake \quad Lukas Wesemann \\[8pt]
  \textit{Base Compute, Melbourne, Australia} \\
}

\date{}

\usetikzlibrary{calc}

\newcommand{\dotbase}{\texttt{.base}}

\begin{document}

\maketitle

\begin{abstract}
Local inference depends on quantisation: a standard laptop with 24\,GB memory can hold a 27B model at 4--5 bits per weight, but not at full precision. Every quantised model deviates from the original, and in agentic use cases these deviations compound over many steps. BaseQuant builds quantised models that minimise the difference to the full-precision model at any given file size. It assigns the optimal format to each tensor, uses K-quants and i-quants, calibrates rounding with an importance matrix and GPTQ,
and draws its calibration data from the distribution the model sees in deployment. We have released BaseQuant versions
of seven dense and mixture-of-experts models, each as a \dotbase{} bundle for BaseRT and as a GGUF for llama.cpp. BaseQuant achieves lower KL divergence from the full-precision model than any reference quantisation for the released models. At the recommended Medium size, for example, KL divergence is $81\%$ lower for Gemma~4 E4B-it, $69\%$ for Bienenelfe-Mini, and $15\%$ for Qwen4-35B-A3B and Qwen3.8-27B. All models are available at \url{https://huggingface.co/collections/basecompute/basequant-v1}.
\end{abstract}

\section{Introduction}

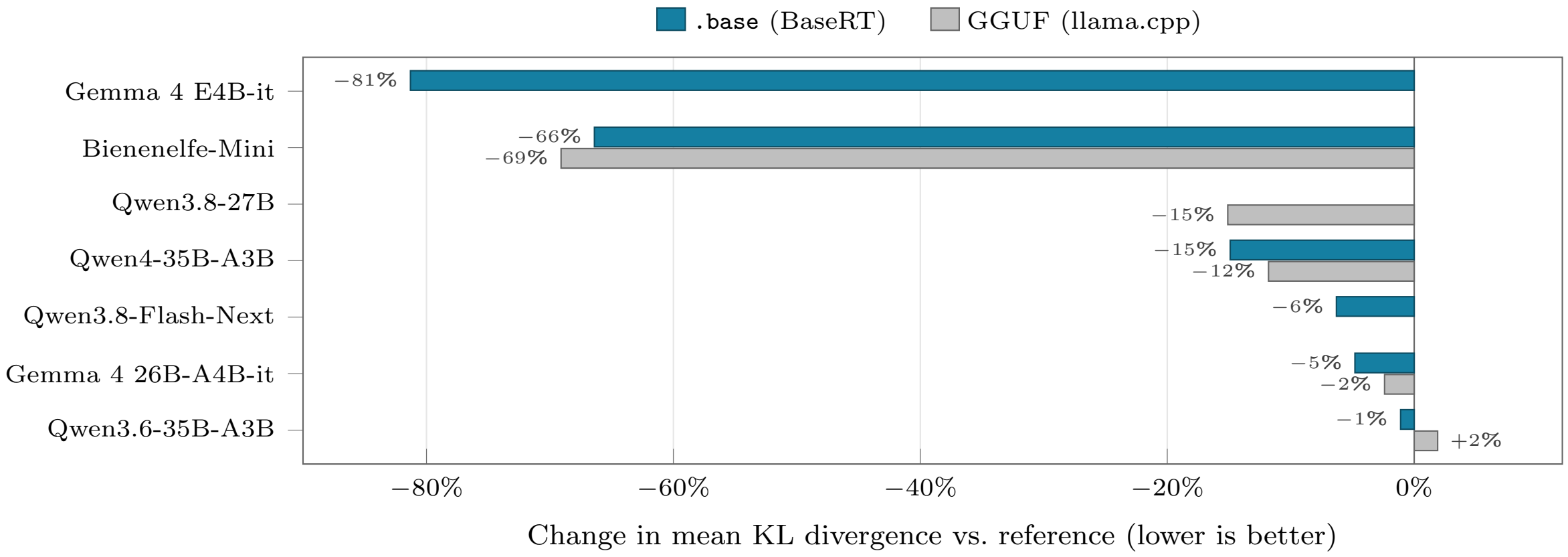
\begin{figure}[t]
\centering
\begin{tikzpicture}
  \begin{axis}[
    width=0.85\linewidth, height=5.6cm,
    xbar, bar width=5.5pt,
    xmin=-90, xmax=12, xtick={-80,-60,-40,-20,0},
    xticklabel={\pgfmathprintnumber{\tick}\%},
    xlabel={Change in mean KL divergence vs.\ reference (lower is better)}, xlabel style={font=\footnotesize},
    ymin=-0.6, ymax=6.6,
    ytick={0,1,2,3,4,5,6},
    yticklabels={{Qwen3.6-35B-A3B}, {Gemma~4 26B-A4B-it}, {Qwen3.8-Flash-Next}, {Qwen4-35B-A3B},
                 {Qwen3.8-27B}, {Bienenelfe-Mini}, {Gemma~4 E4B-it}},
    yticklabel style={font=\scriptsize},
    xticklabel style={font=\scriptsize},
    xmajorgrids, grid style={black!10}, axis line style={black!60}, tick style={black!60},
    xtick pos=bottom, ytick pos=left,
    extra x ticks={0}, extra x tick labels={}, extra x tick style={grid style={black!60}},
    nodes near coords={\pgfmathprintnumber[showpos, fixed, precision=0]{\pgfplotspointmeta}\%},
    nodes near coords style={font=\tiny\bfseries, text=black!75},
    point meta=x,
    legend style={font=\scriptsize, draw=none, fill=none, at={(0.5,1.02)}, anchor=south, legend columns=2,
                  /tikz/every even column/.append style={column sep=10pt}},
    legend image code/.code={\draw[#1] (0cm,-0.08cm) rectangle (0.28cm,0.14cm);},
  ]
    \addplot[fill=basecompute, draw=basecompute!60!black, bar shift=3pt] coordinates {
      (-81.3,6) (-66.4,5) (-14.9,3) (-6.3,2) (-4.8,1) (-1.1,0)};
    \addplot[fill=black!25, draw=black!60, bar shift=-3pt] coordinates {
      (-69.1,5) (-15.1,4) (-11.8,3) (-2.4,1) (1.9,0)};
    \legend{\texttt{.base} (BaseRT), GGUF (llama.cpp)}
  \end{axis}
\end{tikzpicture}
\caption{Change in mean KL divergence from BF16 against the reference quantisation of the same size, at size Medium.}
\label{fig:medium}
\end{figure}

Running a model on the device that uses it keeps data private, removes per-token cost and network latency, and keeps
working offline. Memory capacity is a core limitation. In original precision (BF16), a 27B dense model needs 54\,GB
for its weights and a 35B mixture-of-experts (MoE) model 70\,GB, which is more than standard laptops have. Decoding is also bound by memory bandwidth, since
every generated token reads every active weight. At 4--5 bits per weight, the same models fit in 16--24\,GB and decode
about three times faster. Quantisation decides which models run locally at all.

Quantisation is lossy by definition, and benchmark scores often hide the loss. Two quantised models with the same benchmark accuracy can disagree
with the original on many individual answers~\citep{dutta2024accuracy}. Agents make this worse: an agent calls the
model many times per task, each call conditioned on the previous ones, so a small deviation at every step becomes a
large one by the end of the task. Our goal is therefore fidelity: at a given size, a quantised model whose next-token
distribution is as close as possible to the full-precision model's on the inputs it will actually see. We measure this
directly as KL divergence.

BaseQuant combines established techniques (mixed formats, K-quants, imatrix, and GPTQ) with calibration data that
matches deployment. Our contributions are:

\begin{itemize}
  \item \textbf{BaseQuant method} (Section~\ref{sec:method}): per-tensor mixed formats, calibration-aware rounding,
        and representative calibration data.
  \item \textbf{Seven released models} (Section~\ref{sec:formats}), from a 0.65B-active MoE to an 81\,GB-resident one,
        shipped as \dotbase{} bundles for BaseRT and as GGUFs for llama.cpp.
  \item \textbf{Evaluation at size Medium} (Section~\ref{sec:eval}) of every model against the reference
        quantisation of the same size.
\end{itemize}

\section{Related Work}

\paragraph{Post-training quantisation.} Round-to-nearest (RTN) maps each group of weights to a low-bit grid with a
shared scale. GPTQ~\citep{frantar2022gptq} rounds a layer column by column and updates the remaining columns to
compensate for each error, using calibration activations. AWQ~\citep{lin2023awq} scales the channels that carry large
activations before rounding.

\paragraph{Local quantisations.} llama.cpp~\citep{llamacpp} and its GGUF format are the standard for local inference.
Its K-quants~\citep{llamacpp_kquants} store weights in blocks with quantised scales, its i-quants use non-uniform grids
for low bit widths, and its importance matrix (imatrix)~\citep{llamacpp_imatrix} weights rounding error by how
strongly each channel is activated on calibration text. Unsloth's dynamic GGUFs~\citep{unsloth2025dynamic} keep
selected layers at higher precision and are the most widely used quantisations of new open-weight models.

\section{BaseQuant}
\label{sec:method}

BaseQuant starts from the original BF16 checkpoint and a target file size, and produces the model closest to BF16
that fits it. It builds on three techniques: mixed formats, calibration-aware rounding, and representative calibration
data.

\paragraph{Mixed formats.} Tensors differ widely in how much error they tolerate, so BaseQuant chooses a format for
each tensor rather than for the model. The bulk of the parameters, the feed-forward weights or routed experts, sit at
3--5 bits (e.g.\ IQ4\_XS, Q4\_K, Q5\_0). Small, sensitive tensors such as attention projections in MoE models,
shared experts, and recurrent-state parameters stay at 8 bits or BF16. Formats also vary with depth: in Qwen3.8-27B
Medium, 47 of the 65 \texttt{ffn\_gate} matrices are IQ4\_XS and 18 are Q5\_K.

\paragraph{Calibration-aware rounding.} Instead of treating every weight in a block alike, BaseQuant weights rounding
error by how the model uses each weight. GGUFs are quantised with an importance matrix computed in llama.cpp.
\dotbase{} bundles can also use GPTQ: in Gemma~4 E4B-it, $61\%$ of the weights are GPTQ-rounded.

\paragraph{Representative calibration data.} The importance matrix, GPTQ, and the choice of formats all minimise error on
the calibration data, so the quantised model is fitted to that distribution. Local models run through their chat template,
often with reasoning enabled, and in agentic use with tool schemas, tool calls, and tool results, which activate the
model differently from plain text. Code, mathematics, long documents, and other languages each activate different
channels and, in MoE models, different experts; an expert the calibration data rarely reaches gets little signal.
BaseQuant's calibration data therefore covers this mix. All evaluation data is held out from it.

\subsection{\texttt{.base} and GGUF}
\label{sec:formats}

Table~\ref{tab:medium} lists the released models. Each ships as a \dotbase{} bundle and as a GGUF. The GGUFs use only llama.cpp's own formats, so they run unmodified in llama.cpp and the tools built on it, as
drop-in replacements for the quantisations users already run. The \dotbase{} bundle is the native format of BaseRT, our
inference engine for Apple Silicon~\citep{basert2026}. It carries everything needed to serve the model, including the vision tower and
the multi-token-prediction head for speculative decoding, and is not limited to llama.cpp's formats, so it can hold
GPTQ-rounded weights with per-group scales. BaseRT is also faster: on an Apple M4 Max, the Bienenelfe-Mini bundle runs
$1.52\times$ faster than the GGUF of the same size in llama.cpp. Superfluid~\citep{superfluid2026} serves either format
directly from its Hugging Face repository.

\section{Evaluation}
\label{sec:eval}

\paragraph{Setup.} We compare each Medium build with the reference quantisation of the same size: Unsloth's for six
models and Aleph Alpha's own Q4\_K\_M for Bienenelfe-Mini. We report the mean KL divergence $\mathrm{KL}(p_t \,\|\, q_t)$
between the next-token distributions of the BF16 model $p$ and the quantised model $q$ over all scored positions $t$,
with both scored along the same text. GGUFs are scored in llama.cpp and \dotbase{} bundles in BaseRT. Qwen3.8-27B and
Gemma~4 E4B-it are measured on 140 prompts from seven public datasets, including the agent trajectories of
OpenHands~\citep{wang2024openhands} and SWE-agent~\citep{yang2024sweagent}, which the BF16 model continues for 512
tokens. The later models are measured on a held-out set of 58 prompts in ten categories (agentic coding, chat, code,
long context, maths, multilingual, prose, research, science, tool use), about 30,000 tokens per model.

\begin{table}[t]
\centering
\caption{BaseQuant V1 at size Medium: mean KL divergence from BF16 (lower is better) against the reference
quantisation of the same size. Sizes are file sizes, with the resident GPU size in parentheses where it differs. A dash marks a format that was not released or not measured.}
\label{tab:medium}
\footnotesize
\setlength{\tabcolsep}{3.5pt}
\begin{tabular}{@{}l l l rrr@{}}
\toprule
 & & & \multicolumn{3}{c}{KL divergence from BF16} \\
\cmidrule(l){4-6}
Model & Size & Reference & Reference & GGUF & \dotbase{} \\
\midrule
Qwen3.8-27B (dense)          & 16.4\,GB          & Unsloth UD-Q4\_K\_M   & $0.00861$ & $\mathbf{0.00731}$ & --- \\
Gemma~4 E4B-it (dense)       & 5.0\,GB           & Unsloth Q4\_K\_M      & $0.03191$ & ---                & $\mathbf{0.00597}$ \\
Bienenelfe-Mini (12B-A0.65B) & 8.2\,GB           & Aleph Alpha Q4\_K\_M  & $0.03522$ & $\mathbf{0.01090}$ & $0.01183$ \\
Qwen4-35B-A3B                & 49.0\,GB (24.5)   & Unsloth UD-Q4\_K\_XL  & $0.02716$ & $0.02395$          & $\mathbf{0.02312}$ \\
Qwen3.8-Flash-Next           & 140.3\,GB (81.4)  & Unsloth UD-Q4\_K\_XL  & $0.00830$ & ---                & $\mathbf{0.00778}$ \\
Gemma~4 26B-A4B-it           & 16.9\,GB          & Unsloth UD-Q4\_K\_XL  & $0.07127$ & $0.06957$          & $\mathbf{0.06783}$ \\
Qwen3.6-35B-A3B              & 22.1\,GB          & Unsloth UD-Q4\_K\_M   & $0.00467$ & $0.00476$          & $\mathbf{0.00462}$ \\
\bottomrule
\end{tabular}
\end{table}

\paragraph{Results.} Table~\ref{tab:medium} and Figure~\ref{fig:medium} show every Medium build. The gains are largest
on the two smallest models. Gemma~4 E4B-it has $81\%$ lower KL divergence than Unsloth's Q4\_K\_M, is closer on 139 of
140 prompts, and agrees with BF16 on the top-1 token over 32-token greedy continuations $99.1\%$ of the time, against
$97.3\%$. Bienenelfe-Mini is about three times closer to BF16 than Aleph Alpha's own quantisation, in every one of the
ten categories. Qwen3.8-27B and Qwen4-35B-A3B are $15\%$ closer; Qwen3.8-27B by $13$--$22\%$ on the agent and
function-calling prompts and $22\%$ on held-out tool-call turns. Against Unsloth's dynamic quantisations of the larger
MoE models, which already keep sensitive tensors at higher precision, the gains are smaller: $5\%$ for Gemma~4
26B-A4B-it, $6\%$ for Qwen3.8-Flash-Next, and $1\%$ for Qwen3.6-35B-A3B. On these three models BaseQuant is closer in
most categories but further in some, such as maths and research on Qwen3.6-35B-A3B.

\section{Conclusion}

Quantisation decides which models run locally, and fidelity decides how much of the original model survives,
especially for agents. BaseQuant combines mixed formats, K-quants, imatrix, and GPTQ with calibration data that matches
deployment, and ships models for both BaseRT and llama.cpp. It is closer to the full-precision model than the
reference of the same size for every released model, by up to $81\%$ at size Medium. All models
are available at \url{https://huggingface.co/collections/basecompute/basequant-v1}.

\bibliographystyle{unsrtnat}
\bibliography{references}

\end{document}